\RequirePackage{fix-cm}
\documentclass[10pt,twocolumn,letterpaper]{article}
\usepackage[T1]{fontenc}
\usepackage[pass]{geometry}
\usepackage[pagenumbers]{cvpr}
\usepackage{amsmath,amssymb}
\usepackage{graphicx,booktabs,multirow}
\usepackage{microtype}
\newcommand{\method}{DynaSeal}

\newcommand{\clip}{\operatorname{clip}}
\newcommand{\resize}{\operatorname{Resize}}

\usepackage{colortbl}
\usepackage{placeins}

\usepackage{adjustbox}

\usepackage{tabularx}

\AtBeginDocument{%
  \captionsetup{skip=3pt}%
  \setlength{\textfloatsep}{8pt plus 2pt minus 2pt}%
  \setlength{\dbltextfloatsep}{8pt plus 2pt minus 2pt}%
  \setlength{\floatsep}{8pt plus 2pt minus 2pt}%
  \setlength{\dblfloatsep}{8pt plus 2pt minus 2pt}%
  \setlength{\intextsep}{8pt plus 2pt minus 2pt}%
}

\AddToHook{cmd/appendix/before}{%
  \captionsetup{skip=10pt}%
  \setlength{\textfloatsep}{20pt plus 2pt minus 4pt}%
  \setlength{\dbltextfloatsep}{20pt plus 2pt minus 4pt}%
  \setlength{\floatsep}{12pt plus 2pt minus 2pt}%
  \setlength{\dblfloatsep}{12pt plus 2pt minus 2pt}%
  \setlength{\intextsep}{12pt plus 2pt minus 2pt}%
}

\definecolor{cvprblue}{rgb}{0.21,0.49,0.74}
\usepackage[pagebackref,breaklinks,colorlinks,allcolors=cvprblue]{hyperref}
\title{DynaSeal: Robust Video Watermarking for Dynamic Partial Screen-Shooting}
\newcommand{\envelope}{\raisebox{.1em}{\begingroup\setlength{\unitlength}{1bp}\begin{picture}(10,7)\linethickness{.6bp}\put(0,0){\framebox(10,6.8){}}\qbezier(0,6.8)(2.5,4.9)(5,3)\qbezier(5,3)(7.5,4.9)(10,6.8)\end{picture}\endgroup}}
\author{Wanjing He$^{1}$\quad Jinchang Xu$^{2}$\quad Fangyuan Zhao$^{2}$\quad Peidong Jia$^{2}$\quad Yi Hou$^{2}$\quad Rui Ma$^{2}$\,\envelope\\[3pt]
\normalsize $^{1}$Beijing University of Posts and Telecommunications\qquad $^{2}$Peking University}
\hypersetup{pdftitle={DynaSeal: Robust Video Watermarking for Dynamic Partial Screen-Shooting},pdfauthor={Wanjing He, Jinchang Xu, Fangyuan Zhao, Peidong Jia, Yi Hou, Rui Ma}}
\makeatletter
\patchcmd{\@maketitle}{\vskip .375in}{\vskip -.16in}{}{}
\makeatother
\begin{document}
\maketitle
\AddToHookNext{shipout/foreground}{%
  \put(58.5bp,-716bp){\rule{141bp}{.4bp}}%
  \put(58.5bp,-726bp){\small Wanjing He: 241113620@bupt.edu.cn\qquad
    \envelope\ Rui Ma (corresponding author): ruima@pku.edu.cn}%
}
\begin{abstract}
External cameras can bypass download and software capture restrictions by recording part of a screen. Screen-camera imaging degrades watermark signals, while camera motion dynamically alters geometry and visibility, making recovery from short recordings difficult. To address this challenge, we propose \textbf{DynaSeal}, a robust video watermarking framework for recovering embedded messages from short screen-camera recordings with dynamically varying visible regions. DynaSeal jointly simulates appearance and dynamic distortions during training. The appearance module combines physics-based imaging simulation with dual-frequency neural compensation to approximate real screen-shooting appearance at coarse and fine scales. The dynamic module uses a Handheld Camera Motion (HCM) model to jointly simulate geometry and visibility changes, together with short-window sampling and temporal attacks to model limited and irregular observations. In real dynamic screen-shooting experiments, DynaSeal achieves 96.13\% mean bit accuracy and 90.38\% with only 1.00~s of footage and a crop retaining 50.00\% of the localized playback region. It also maintains robustness to common digital distortions. The source code will be released publicly.
\end{abstract}

\section{Introduction}
\label{sec:intro}
\begin{figure}[t]
    \centering
    \includegraphics[width=\linewidth]{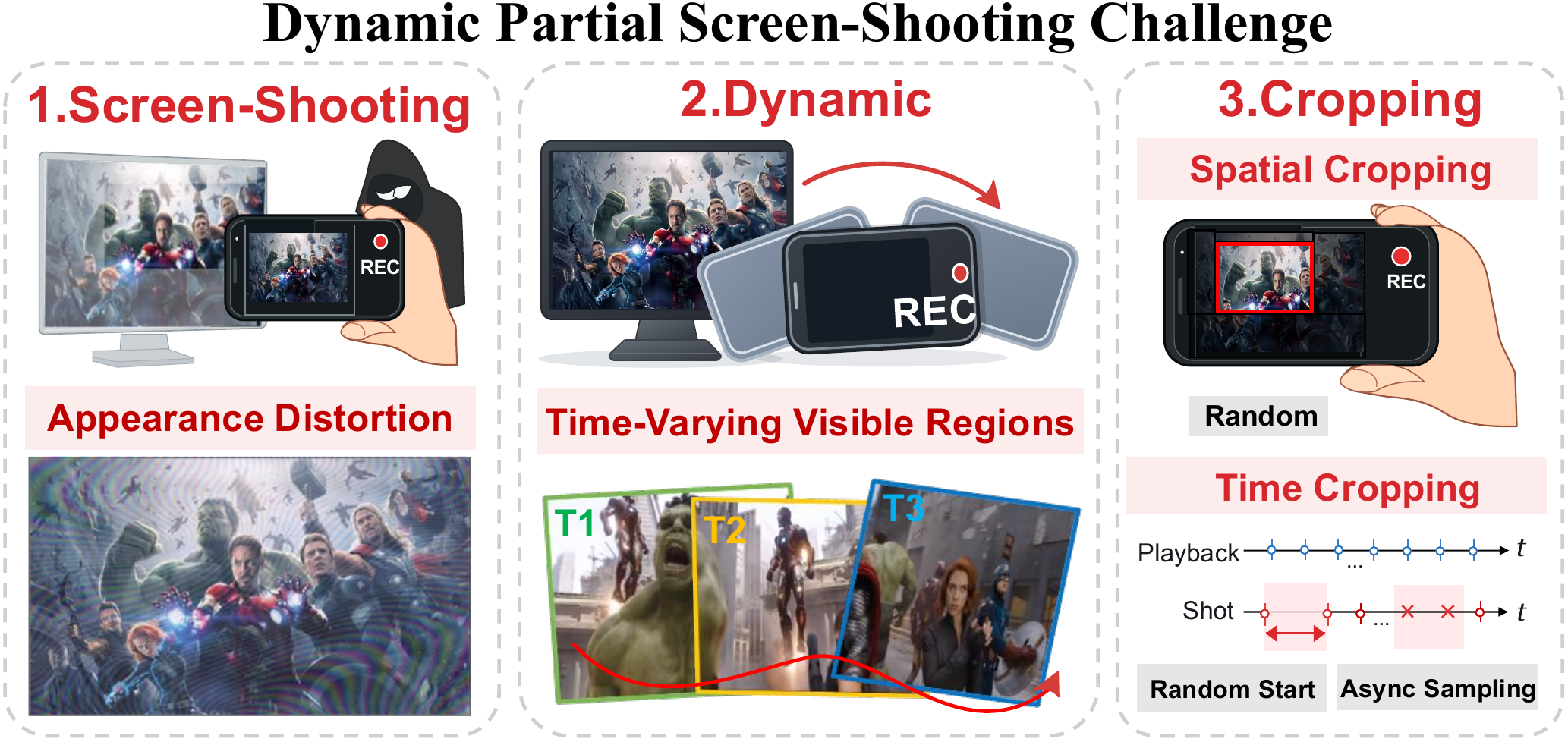}
    \caption{\textbf{Challenges of dynamic partial screen-shooting:} appearance degradation, changing visible regions, and short asynchronous observations.}
    \label{fig:teaser}
\end{figure}

External cameras can bypass download and software capture restrictions by recording short clips of part of the screen. Robust video watermarking supports content tracing by recovering embedded messages from recorded content. However, camera motion introduces imaging degradation and geometric distortion while continuously changing which screen region is captured. As illustrated in Fig.~\ref{fig:teaser}, we study dynamic partial screen-camera capture, aiming to reliably recover watermark messages from short recordings with time-varying visible regions.

This task presents three related challenges. First, screen-camera imaging introduces color shifts, blur, moir\'e, and noise, altering the appearance and frequency characteristics of the embedded watermark signal. Second, camera motion induces content displacement, time-varying perspective distortion, and visibility changes, altering the watermark information available in each frame and complicating message recovery. Third, short recordings limit the number of frames available for recovery, while asynchronous playback and acquisition further change the effective observations. Together, these factors require recovery to accommodate appearance degradation, dynamic partial visibility, and limited temporal observations.

Existing video watermarking primarily uses digital attacks to improve robustness\textsuperscript{\cite{videoseal,pixelseal}}. Screen-camera methods simulate imaging degradation to accommodate physical shooting\textsuperscript{\cite{pimog,dobmark}}, partial-content methods address local message recovery\textsuperscript{\cite{wam,ropass}}, and video screen-shooting studies use spatiotemporal modeling and synchronization to handle acquisition distortions\textsuperscript{\cite{reshot3dunet,recmark}}. However, in dynamic partial screen-shooting, camera motion continuously changes the screen regions covered by successive frames, while imaging degradation and limited temporal observations jointly constrain the available watermark information. Therefore, a key challenge remains how to jointly model real screen-camera appearance, motion-driven visibility changes, and short-duration observation constraints for reliable message recovery.

To this end, we propose \method, a robust video watermarking framework for dynamic partial screen-shooting that jointly simulates appearance and dynamic distortions during training. The appearance module combines physics-based imaging simulation with dual-frequency neural compensation to reduce discrepancies from real screen-shooting at coarse and fine scales. The dynamic module uses a Handheld Camera Motion (HCM) model to generate continuous trajectories that jointly determine geometric distortion and visibility within a finite camera field of view. Short-window sampling and temporal attacks further model limited and irregular observations. At matched embedding quality, \method\ achieves 96.13\% mean bit accuracy in real dynamic screen-shooting, outperforming the strongest baseline, PixelSeal\textsuperscript{\cite{pixelseal}}, by 5.98 percentage points. With only 1.00~s of footage and a crop retaining 50.00\% of the localized playback region, it achieves 90.38\% accuracy, exceeding the strongest baseline under this condition by 3.93 percentage points. \method\ also maintains robustness to conventional digital attacks: at native embedding strength, it achieves 99.11\% accuracy under heavy JPEG compression and 99.68\% under high-severity Gaussian noise.

Our contributions are threefold:
\begin{itemize}
    \item \textbf{Realistic appearance simulation.} We develop an Appearance Distortion module combining physics-based imaging simulation with dual-frequency neural compensation to reduce appearance discrepancies between simulation and real screen-shooting at coarse and fine scales.
    \item \textbf{Motion-aware distortion modeling.} We introduce a Dynamic Distortion module combining HCM with temporal attacks to jointly simulate motion-induced geometry and visibility changes alongside temporal perturbations, supporting reliable watermark recovery from short recordings of real dynamic partial screen-shooting.
    \item \textbf{Comprehensive validation.} We conduct comprehensive evaluations across diverse simulated and real dynamic partial screen-shooting conditions. \method\ achieves state-of-the-art watermark recovery under the evaluated conditions while maintaining robustness to conventional digital attacks.
\end{itemize}

\section{Related Work}
\label{sec:related}
\paragraph{Robust Image and Video Watermarking.}
Learning-based image watermarking typically adopts an end-to-end framework that jointly trains an embedder and an extractor with a distortion layer\textsuperscript{\cite{hidden}}, using digital distortion augmentation to improve robustness to content editing and geometric transformations. Subsequent work improves visual quality and recovery through watermark representations, embedding strategies, and training mechanisms\textsuperscript{\cite{redmark,rosteals,trustmark,cin,deend,deeptemplate,mbrs,distagnostic,arwgan}}, and extends global message extraction to localized watermark detection and recovery\textsuperscript{\cite{wam}}. Video watermarking methods, including VideoSeal\textsuperscript{\cite{videoseal}} and PixelSeal\textsuperscript{\cite{pixelseal}}, further exploit inter-frame correlations and temporal redundancy through video-level training, multiscale spatiotemporal embedding, and cross-frame aggregation to stabilize recovery\textsuperscript{\cite{rivagan,dvmark}}. However, these methods and related robustness evaluations\textsuperscript{\cite{videomarkbench}} primarily address digital-domain distortions, whereas real screen-shooting additionally involves physical imaging degradation introduced by displays and cameras.

\paragraph{Screen-Shooting Distortions and Partial Recovery.}
Screen-shooting watermarking extends distortion modeling from the digital domain to physical imaging. StegaStamp\textsuperscript{\cite{stegastamp}} and RIHOOP\textsuperscript{\cite{rihoop}} simulate photographic distortions; PIMoG\textsuperscript{\cite{pimog}}, DoBMark\textsuperscript{\cite{dobmark}}, and related methods further decompose the screen-camera channel into major appearance and geometric distortions; DeNoL\textsuperscript{\cite{denol}} and S2R\textsuperscript{\cite{s2r}} learn channel degradation from few-shot and unpaired data, respectively. For partial views, existing studies improve local recoverability through keypoint-guided embedding, instance-level embedding, and blockwise redundancy\textsuperscript{\cite{fpsmark,instancewatermark,frfsqt,ssrw2019}}, and achieve geometric resynchronization through symmetric structures or independent localization\textsuperscript{\cite{rwpscdld,ropass}}. However, these methods mainly address individual images and do not fully account for visibility changes caused by handheld camera motion in video screen-shooting.

\paragraph{Dynamic Video Screen-Shooting and Spatiotemporal Degradation.}
Compared with image screen-shooting, video screen-shooting additionally introduces temporal inconsistencies between playback and acquisition. LFM\textsuperscript{\cite{lfm}} learns a camera--display transfer function for hidden message transmission through screen-displayed video, while other studies improve recovery after video re-shooting through spatiotemporal modeling and synchronization\textsuperscript{\cite{mizushima,reshot3dunet}}. RecMark\textsuperscript{\cite{recmark}} further models sampling distortions caused by frame-rate mismatch and introduces temporal synchronization. However, in handheld video screen-shooting, camera motion not only introduces time-varying geometric distortion but also continuously changes the screen regions covered by the received frames, producing motion-dependent dynamic spatial cropping. Short recordings and asynchronous sampling further limit the available spatiotemporal watermark evidence, making message recovery face the joint challenge of dynamic spatial cropping and temporal degradation. Video watermark recovery under these combined degradations remains insufficiently explored.

\section{Method}
\label{sec:method}
\begin{figure*}[t]
\centering\includegraphics[width=0.98\linewidth]{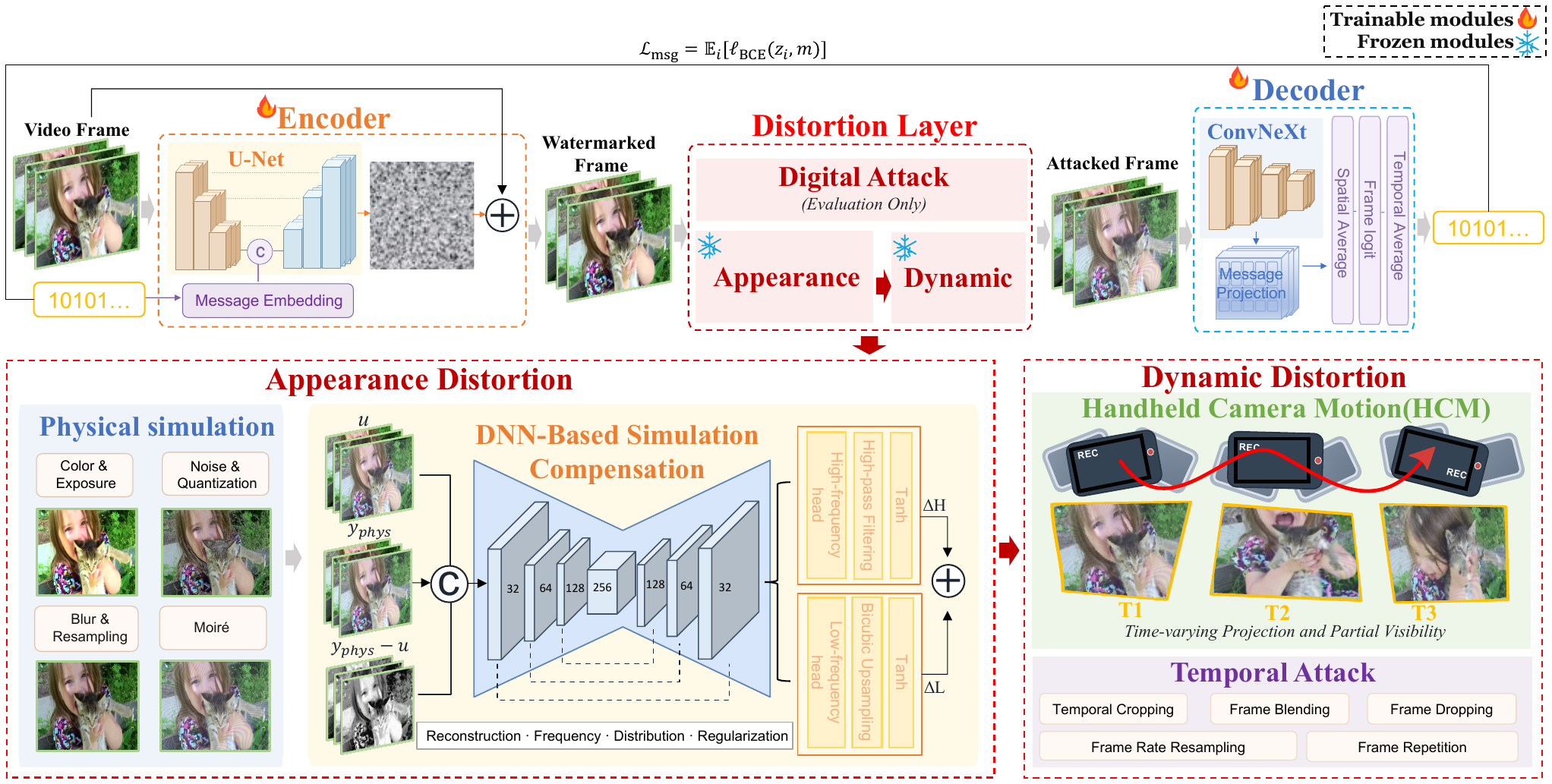}
\caption{\textbf{Overview of DynaSeal.} Appearance and dynamic distortions jointly simulate screen-camera capture.}
\label{fig:framework}
\end{figure*}

\subsection{Overview of DynaSeal}
\label{sec:overview}
As shown in Figure~\ref{fig:framework}, DynaSeal embeds a shared message $m\in\{0,1\}^{128}$ into video $X=\{x_t\}_{t=0}^{T-1}$ and trains an Encoder--Decoder through a screen-shooting simulator. At inference, the Decoder recovers messages from preprocessed real recordings.

\paragraph{Watermark Encoder.}
\label{sec:encoder}
A U-Net $r_\theta$ fuses message embeddings with bottleneck features to predict a single-channel luminance residual. We resize it to the source resolution, modulate it with a fixed just-noticeable-difference (JND) map $J$, and broadcast it across RGB channels:
\begin{equation}
\widetilde{x}_t=\clip\!\left(x_t+\lambda J(x_t)\odot\resize\!\left(r_\theta(x_t,m)\right),0,1\right),
\label{eq:embed}
\end{equation}
Here, $\lambda$ controls embedding strength and $\odot$ denotes elementwise multiplication.

\paragraph{Distortion Pipeline.}
\label{sec:simulation}
The watermarked sequence $\widetilde X$ passes through framewise appearance distortion $\mathcal A$, HCM rendering $\mathcal H$, short-window sampling $\mathcal C_{s,n}$, and temporal attacks $\mathcal T$ to produce the received sequence:
\begin{equation}
Y=\mathcal T\!\left(\mathcal C_{s,n}\!\left(\mathcal H\!\left(\mathcal A(\widetilde X)\right)\right)\right).
\label{eq:chain}
\end{equation}
Here, $s$ and $n$ denote the starting frame and window length, respectively.

\paragraph{Message Decoder.}
\label{sec:decoder}
The Decoder uses a ConvNeXt V2-Tiny backbone\textsuperscript{\cite{convnextv2}} with a prediction head and spatial averaging to obtain message logits $z_i$ for each received frame $y_i$. We average the logits across the clip and threshold them to recover the message:
\begin{equation}
z_i=D_\phi(y_i),\quad \bar z=\frac{1}{N_r}\sum_{i=1}^{N_r}z_i,\quad \widehat m_k=\mathbf{1}\{\bar z_k>0\}.
\label{eq:tla}
\end{equation}
Here, $\phi$ denotes Decoder parameters, $N_r$ is the number of received frames, and $\mathbf{1}\{\cdot\}$ is the indicator function. This readout accepts variable-length clips without camera-motion parameters or framewise geometric correspondence.

\subsection{Appearance Distortion}
\label{sec:physical}
We approximate screen-camera appearance using physical simulation followed by dual-frequency neural compensation.

\paragraph{Physical Simulation.}
Given a watermarked frame $u$, the physical simulator produces $y_{\mathrm{phys}}$ through photometric and color transformations, blur, resampling, moir\'e, noise, and quantization to approximate display--camera appearance degradation. Moir\'e uses spectral priors from real recordings. The module preserves image geometry, leaving geometric distortion and visibility changes to the dynamic module.

\paragraph{Dual-Frequency DNN Compensation.}
To reduce appearance discrepancies between physical simulation and real screen-shooting, we use a dual-band residual refinement network (DBRR). A U-shaped backbone extracts features from the channel-wise concatenation $f_0=\operatorname{Concat}(u,y_{\mathrm{phys}},y_{\mathrm{phys}}-u)$. The low-frequency branch predicts brightness and color corrections:
\begin{equation}
\Delta_L=a_L\tanh\!\left(\operatorname{Up}(g_L(f_b))\right).
\label{eq:appearance-low}
\end{equation}
Here, $f_b$ denotes bottleneck features, $g_L$ is a convolutional prediction head, Up denotes bicubic upsampling, and $a_L$ bounds the correction amplitude. The high-frequency branch refines fine-scale appearance:
\begin{equation}
\Delta_H=a_H\tanh\!\left(\operatorname{HP}(g_H(f_h))\right).
\label{eq:appearance-high}
\end{equation}
Here, $f_h$ denotes full-resolution features, $g_H$ is the corresponding prediction head, and HP extracts high-frequency components by subtracting Gaussian-smoothed predictions. The coefficient $a_H$ bounds their amplitude. The final appearance output is
\begin{equation}
\mathcal A(u)=\clip(y_{\mathrm{phys}}+\Delta_L+\Delta_H,0,1).
\label{eq:appearance}
\end{equation}

\subsection{Dynamic Distortion}
\label{sec:dynamic}
Beyond appearance degradation, camera motion changes both the geometry of screen content and the region visible in a recording. The dynamic module combines HCM with short-window sampling and temporal attacks to model these spatial and temporal variations.

\paragraph{Handheld Camera Motion.}
\label{sec:hcm}
HCM generates a sequence of homographies from rotation, scale, shear, translation, and perspective parameters, then interpolates them into a continuous trajectory $\mathbf H_0(\tau)$. Partial screen-shooting is modeled by composing this trajectory with fixed framing scale and translation:
\begin{equation}
\mathbf H(\tau)=\mathbf T(d_x,d_y)\,\mathbf S\,\mathbf H_0(\tau).
\label{eq:hcm-trajectory}
\end{equation}
Here, $\tau$ denotes continuous time, while $\mathbf S$ and $\mathbf T(d_x,d_y)$ are $3\times3$ scaling and translation matrices. Screen content enters or leaves the fixed camera field of view as motion evolves, producing time-varying geometry and visibility.

Let $\Omega_s$ and $\Omega_c$ denote the source screen and camera domains. A source point is visible when its projection falls inside the camera domain, giving
\begin{equation}
\Omega_{\mathrm{vis}}(\tau)=\{p\in\Omega_s:\pi(\mathbf H(\tau)\bar p)\in\Omega_c\}.
\label{eq:visible-region}
\end{equation}
Here, $\bar p=(p_x,p_y,1)^\top$ is the homogeneous form of $p$, and $\pi(q)=(q_1/q_3,q_2/q_3)^\top$ converts a homogeneous vector $q$ to image coordinates for $q_3\ne0$. The visible area ratio is
\begin{equation}
v(\tau)=\frac{\operatorname{Area}(\Omega_{\mathrm{vis}}(\tau))}{\operatorname{Area}(\Omega_s)}.
\label{eq:visibility}
\end{equation}
Area measures regions on the source plane. No additional fitting rescales the screen into view after framing, allowing $v(\tau)$ to vary with motion and model dynamic partial observations.

\paragraph{Temporal Attacks.}
\label{sec:temporal}
After rendering, we sample short clips while preserving the original trajectory timing, then apply frame dropping, repetition, frame-rate conversion, or adjacent-frame blending. This trains the Decoder to recover messages from limited and irregular observations under dynamic partial visibility.

% Queue the figure early for placement near its discussion.
\begin{figure*}[!t]
\centering\includegraphics[width=\linewidth]{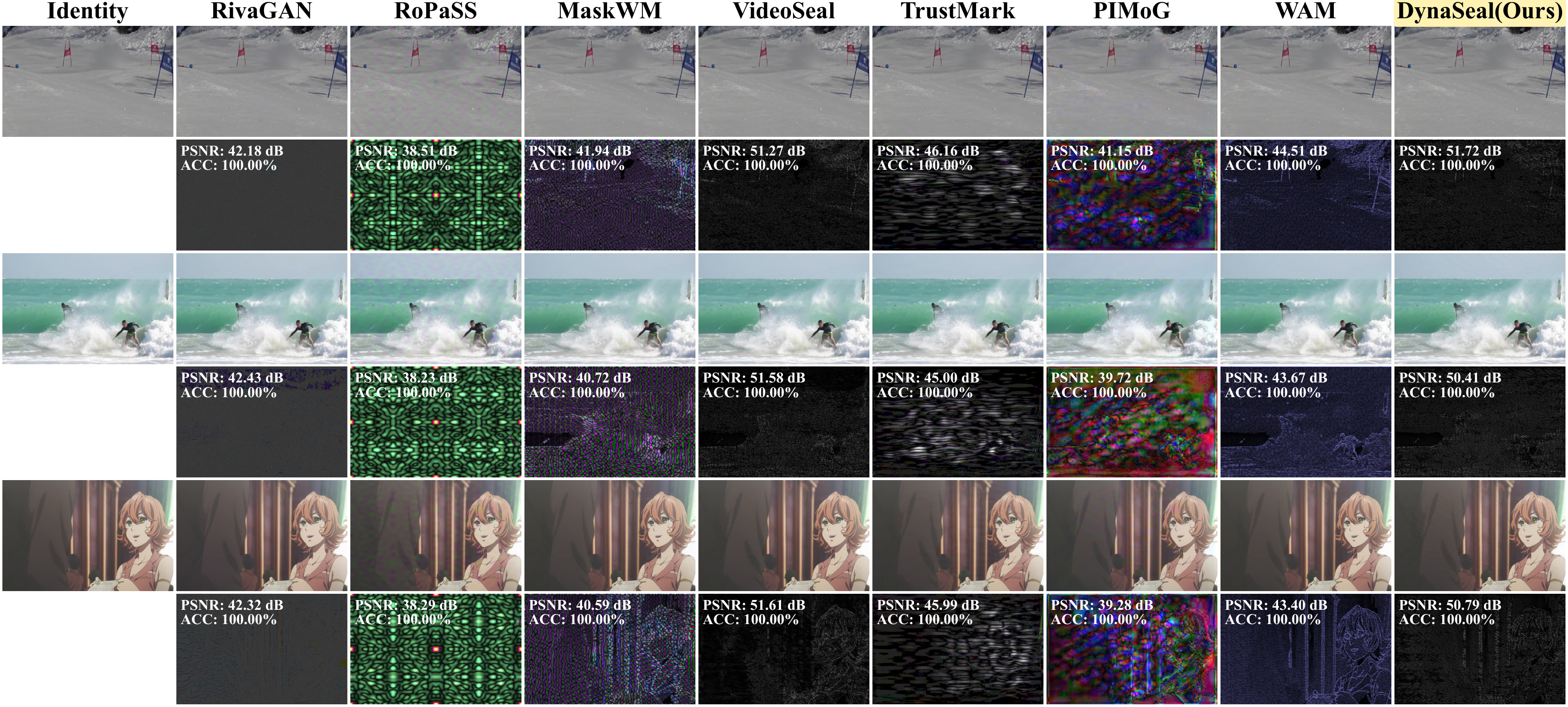}
\caption{\textbf{Watermarked images and residuals.} Absolute RGB residuals are amplified $20\times$; annotations report single-frame PSNR and bit accuracy.}
\label{fig:quality}
\end{figure*}

\subsection{Training Objectives}
\label{sec:training}
\paragraph{Appearance Pretraining.}
We fix the physical simulator and pretrain DBRR on paired source and real screen-shooting images. The objective combines paired-image consistency with real appearance statistics:
\begin{equation}
\mathcal L_{\mathrm{app}}=\mathcal L_{\mathrm{rec}}+\mathcal L_{\mathrm{freq}}+\mathcal L_{\mathrm{stat}}+\lambda_{\mathrm{reg}}\mathcal L_{\mathrm{reg}}.
\label{eq:appearance-loss}
\end{equation}
$\mathcal L_{\mathrm{rec}}$ combines Charbonnier, SSIM, and LPIPS losses; $\mathcal L_{\mathrm{freq}}$ supervises FFT spectra and both frequency branches; and $\mathcal L_{\mathrm{stat}}$ matches texture, color, feature distributions, and histograms using texture/color, MMD, sliced Wasserstein, and histogram losses. $\mathcal L_{\mathrm{reg}}$ sums both branches\textquotesingle{} mean absolute amplitudes. Definitions and weights are provided in the appendix.

\paragraph{Joint Encoder--Decoder Training.}
We then freeze the appearance simulator while retaining input gradients and jointly train the Encoder and Decoder. For a clip carrying message $m$, the message recovery loss is
\begin{equation}
\mathcal L_{\mathrm{msg}}=\frac{1}{N}\sum_{i=1}^{N}\ell_{\mathrm{BCE}}(z_i,m).
\label{eq:message-loss}
\end{equation}
Here, $N$ is the number of supervised received frames, and $\ell_{\mathrm{BCE}}$ denotes binary cross-entropy evaluated from logits and averaged over message bits. Visual supervision is applied before distortion:
\begin{equation}
\mathcal L_{\mathrm{vis}}=\frac{1}{N_s}\sum_{t=1}^{N_s}\bigl[0.1(\rho_t+a_t)+2\max(\rho_t-1.1,0)\bigr].
\label{eq:visual-loss}
\end{equation}
Here, $N_s$ counts source frames used for visual supervision. The ratio $\rho_t$ compares the mean squared embedding perturbation with that of a frozen reference Encoder; $a_t$ measures the mean squared difference between their outputs, normalized by the same reference perturbation energy. Reference outputs use the same source frames and messages. The joint objective is
\begin{equation}
\mathcal L_{\mathrm{joint}}=\mathcal L_{\mathrm{msg}}+0.50\mathcal L_{\mathrm{vis}}.
\label{eq:loss}
\end{equation}
Losses are averaged equally across clips in each batch to jointly optimize message recovery and embedding quality.

\section{Experiments}
\label{sec:experiments}
We first evaluate watermark imperceptibility and appearance simulation fidelity, then compare recovery under simulated and real-world screen-shooting across motion, visibility, and observation-duration conditions. Ablation studies examine the contributions of appearance and dynamic modeling, followed by an evaluation of robustness to digital attacks.

\subsection{Experimental Setup}
\label{sec:setup}
\paragraph{Datasets.} We use source videos and paired screen-camera recordings from RawVDemoire, partitioned by source content into 200 training, 25 development, 25 calibration, and 50 test videos. Appearance simulation fidelity is evaluated on 1,500 image pairs from the development set. We additionally collect 50 fixed-camera and 200 handheld recordings for real-world screen-shooting evaluation.
\paragraph{Baselines.} We compare against VideoSeal\textsuperscript{\cite{videoseal}}, PixelSeal\textsuperscript{\cite{pixelseal}}, PIMoG\textsuperscript{\cite{pimog}}, RivaGAN\textsuperscript{\cite{rivagan}}, MaskWM\textsuperscript{\cite{maskwm}}, TrustMark\textsuperscript{\cite{trustmark}}, WAM\textsuperscript{\cite{wam}}, and RoPaSS\textsuperscript{\cite{ropass}} using public implementations and pretrained weights. Baselines retain their native payloads of 30--256 bits, while DynaSeal embeds 128 bits. For image watermarking methods, we decode individual frames and aggregate decoding scores over time. Main screen-shooting comparisons match embedding quality to 45.00\,dB PSNR and use the same attack conditions and spatiotemporal sampling protocols across methods.
\paragraph{Evaluation Metrics.} Watermark recovery is measured by bit accuracy. PSNR, SSIM, and LPIPS assess the visual quality of watermarked videos relative to their sources. Simulated and real-world screen-shooting results are averaged equally across source videos and recordings, respectively.
\paragraph{Implementation Details.}\label{sec:implementation} Encoder residual prediction and Decoder input use $256\times256$ resolution, while watermark embedding preserves the source resolution with native strength $\lambda=0.20$. AdamW is used for DBRR pretraining and watermark-network training. Additional network configurations, training hyperparameters, and simulation parameters are provided in the supplementary material.

\subsection{Visual Quality and Appearance Fidelity}
\label{sec:visual-fidelity}
\paragraph{Imperceptibility.}

As shown in Figure~\ref{fig:quality}, DynaSeal achieves 50.41--51.72\,dB PSNR at native embedding strength, preserving source structure, color, and local details while maintaining decoding accuracy. Under the same residual visualization settings, its perturbations are weak and lack the pronounced periodic patterns visible in some baselines, indicating high visual quality despite training for dynamic partial screen-shooting.

% Queue the figure early for placement near its discussion.

\begin{figure}[!t]
\centering\includegraphics[width=\linewidth]{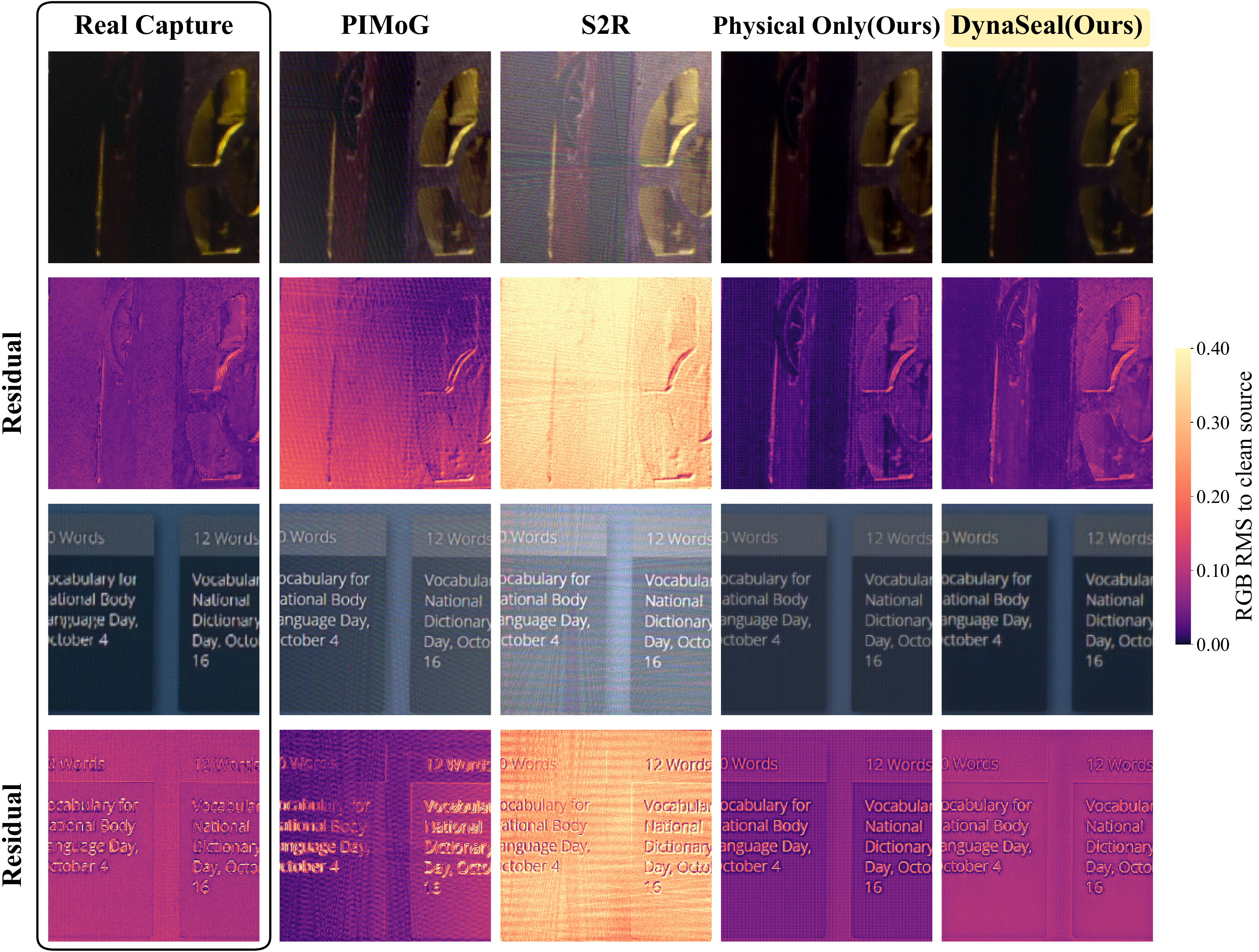}
\caption{\textbf{Screen-shooting appearance simulation.} Residuals show RGB root-mean-square differences from the originals on a shared color scale.}
\label{fig:appearance-residuals}
\end{figure}

\begin{figure*}[!t]
\centering
\begin{minipage}[t]{0.49\linewidth}
\centering\includegraphics[width=\linewidth]{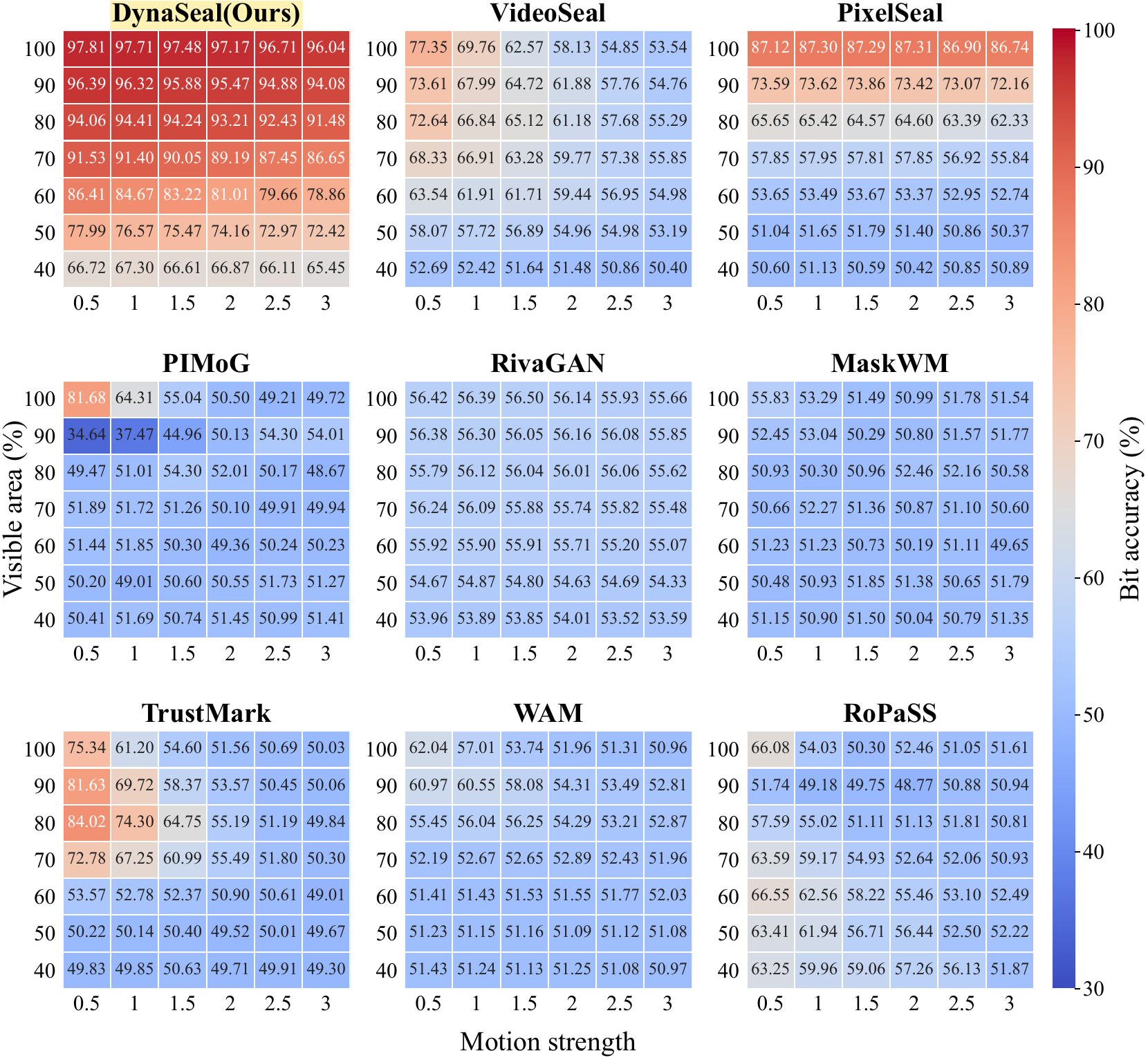}
\end{minipage}
\hfill
\begin{minipage}[t]{0.49\linewidth}
\centering\includegraphics[width=\linewidth]{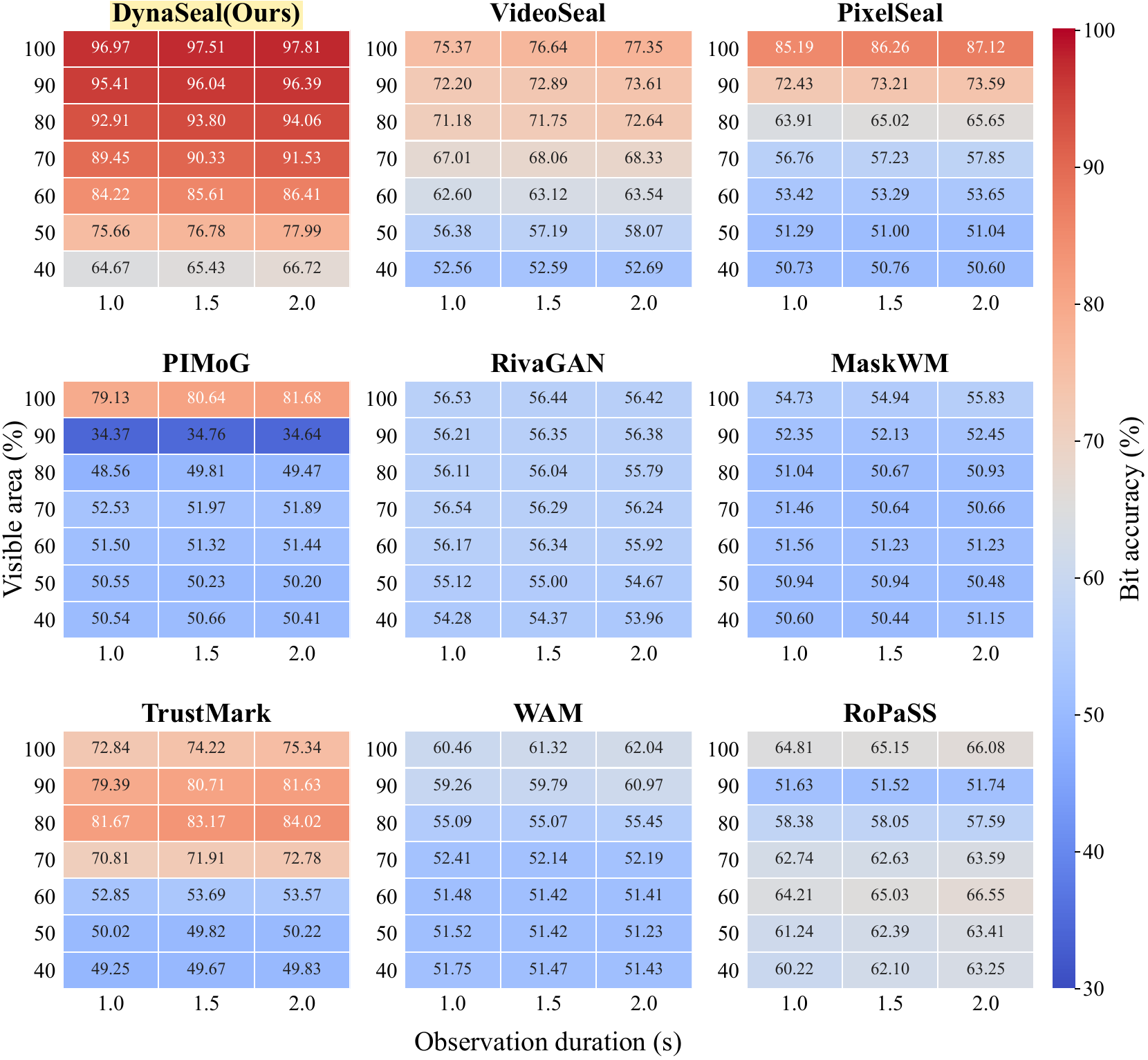}
\end{minipage}
\caption{\textbf{Watermark recovery under simulated screen-camera capture.} \textbf{Left:} Visible area versus motion strength at a fixed duration of 2.00\,s. \textbf{Right:} Visible area versus observation duration at a fixed motion multiplier of 0.5. Colors indicate mean bit accuracy (\%) over 50 test videos and seven temporal attack settings.}
\label{fig:sim-spatiotemporal}
\label{fig:sim-coverage}
\label{fig:sim-area-duration}
\end{figure*}

\paragraph{Appearance Fidelity.}
\label{sec:appearance-simulation}
\begin{table}[!htbp]
\centering
\rmfamily
\small\setlength{\tabcolsep}{1.5pt}
\caption{\textbf{Fidelity comparison of screen-shooting appearance simulators.}}
\label{tab:simulator-level-ab}
{\centering\textit{Paired-Image Fidelity}\par}
\vspace{1pt}
\begin{adjustbox}{max width=\linewidth}
\begin{tabular*}{\linewidth}{@{\extracolsep{\fill}}lrrrrr}
\toprule
Method & PSNR $\uparrow$ & SSIM $\uparrow$ & LPIPS $\downarrow$ & $\Delta E_{00}\downarrow$ & FFT $\downarrow$ \\
\midrule
\textbf{Identity} & 19.17 & 0.65 & 0.44 & 8.86 & 8.00 \\
\textbf{StegaStamp}\textsuperscript{\cite{stegastamp}} & 14.79 & 0.55 & 0.54 & 17.67 & 5.33 \\
\textbf{PIMoG}\textsuperscript{\cite{pimog}} & 18.39 & 0.47 & 0.35 & 10.97 & 6.49 \\
\textbf{S2R}\textsuperscript{\cite{s2r}} & 13.91 & 0.26 & 0.42 & 21.05 & 10.33 \\
\textbf{Physical Only(Ours)} & 22.16 & 0.64 & 0.31 & 6.88 & 4.59 \\
\midrule
\rowcolor[rgb]{1.0,0.95,0.70}
\textbf{DynaSeal(Ours)} & \textbf{22.96} & \textbf{0.65} & \textbf{0.25} & \textbf{6.48} & \textbf{3.99} \\
\bottomrule
\end{tabular*}\end{adjustbox}
\par\vspace{4pt}
{\centering\textit{Distributional Similarity}\par}
\vspace{1pt}
\begin{adjustbox}{max width=\linewidth}
\begin{tabular*}{\linewidth}{@{\extracolsep{\fill}}lrrrrr}
\toprule
Method & W1 $\downarrow$ & KID $\downarrow$ & MMD$^2\downarrow$ & SWD $\downarrow$ & AUROC \\
\midrule
\textbf{Identity} & 60.62 & 23.51 & 114.87 & 24.15 & 0.98 \\
\textbf{StegaStamp}\textsuperscript{\cite{stegastamp}} & 42.86 & 24.88 & 122.80 & 23.61 & 0.99 \\
\textbf{PIMoG}\textsuperscript{\cite{pimog}} & 70.44 & 8.22 & 45.34 & 15.85 & 0.96 \\
\textbf{S2R}\textsuperscript{\cite{s2r}} & 163.78 & 7.72 & 45.10 & 16.12 & 0.98 \\
\textbf{Physical Only(Ours)} & 23.64 & 10.85 & 57.67 & 17.95 & 0.97 \\
\midrule
\rowcolor[rgb]{1.0,0.95,0.70}
\textbf{DynaSeal(Ours)} & \textbf{11.97} & \textbf{1.37} & \textbf{10.55} & \textbf{8.30} & \textbf{0.78} \\
\bottomrule
\end{tabular*}\end{adjustbox}
\par\vspace{2pt}\begin{minipage}{\linewidth}\scriptsize PSNR: dB; FFT/W1/MMD$^2$/SWD: $\times10^3$; KID: $\times10^4$. AUROC measures real--simulated discrimination; values closer to 0.50 are better.\end{minipage}
\end{table}

Table~\ref{tab:simulator-level-ab} evaluates how closely appearance simulation approximates real screen-camera capture at both paired-image and distribution levels. DynaSeal outperforms StegaStamp\textsuperscript{\cite{stegastamp}}, PIMoG\textsuperscript{\cite{pimog}}, and S2R\textsuperscript{\cite{s2r}} across all evaluated metrics. Compared with physical simulation alone, adding dual-frequency DNN compensation increases PSNR from 22.16 to 22.96\,dB and reduces LPIPS from 0.31 to 0.25. KID, scaled by $10^4$ as in Table~\ref{tab:simulator-level-ab}, decreases from 10.85 to 1.37. These results show that combining physical simulation with dual-frequency compensation brings the overall appearance simulation closer to real screen-camera capture.

Figure~\ref{fig:appearance-residuals} visually compares appearance simulations with real screen-camera captures, with all residuals computed relative to the same source image. PIMoG\textsuperscript{\cite{pimog}} produces pronounced regular moir\'{e} patterns, while S2R\textsuperscript{\cite{s2r}} introduces stronger brightness and color shifts. Physical simulation alone retains more source detail and produces weaker residuals than real capture. With dual-frequency DNN compensation, DynaSeal more closely matches the real references in brightness, color, and detail degradation, as well as residual strength and spatial distribution, consistent with the quantitative results in Table~\ref{tab:simulator-level-ab}.

\subsection{Robustness under Simulated Screen-Shooting}\label{sec:simulation-evaluation}
\paragraph{Simulation Setup.} Motion multipliers and framing control motion strength and source visibility, respectively. We apply seven temporal attacks: frame dropping, repetition, resampling at 6/8/12/15\,fps, and adjacent-frame blending. All methods share content, geometry, and temporal conditions, with results averaged equally over 50 test videos and the seven attacks. Detailed parameters are provided in Appendix~\hyperlink{supp-appendix-E}{E}.

\paragraph{Motion Strength and Visibility.}
\label{sec:stages}\label{sec:coverage}

The left panel of Figure~\ref{fig:sim-spatiotemporal} jointly varies source visibility and motion strength over 2.00\,s windows. DynaSeal achieves the highest accuracy across all combinations, remaining at or above 91.48\% with at least 80.00\% visibility. At 70.00\% visibility and the largest motion multiplier, it reaches 86.65\%, exceeding the strongest baseline, VideoSeal\textsuperscript{\cite{videoseal}}, by 30.80 percentage points. Accuracy drops to 65.45\%--67.30\% at 40.00\% visibility, indicating that severe loss of visible information remains a recovery bottleneck.

\paragraph{Observation Duration and Visibility.}
The right panel of Figure~\ref{fig:sim-spatiotemporal} shows that most methods improve with larger visible areas and longer observations. DynaSeal leads across all combinations, reaching 97.81\% with full visibility over 2.00\,s. Even with only 1.00\,s of observation and target visible areas of 50.00\% and 60.00\%, its accuracy remains at 75.66\% and 84.22\%, respectively, exceeding the strongest baseline in both conditions, RoPaSS\textsuperscript{\cite{ropass}}, by 14.42 and 20.01 percentage points. These results demonstrate strong watermark recovery under dynamic, short-duration, and partially visible conditions.

% Queue the figure early for placement near its discussion.
\begin{figure}[!t]
\centering\includegraphics[width=\linewidth]{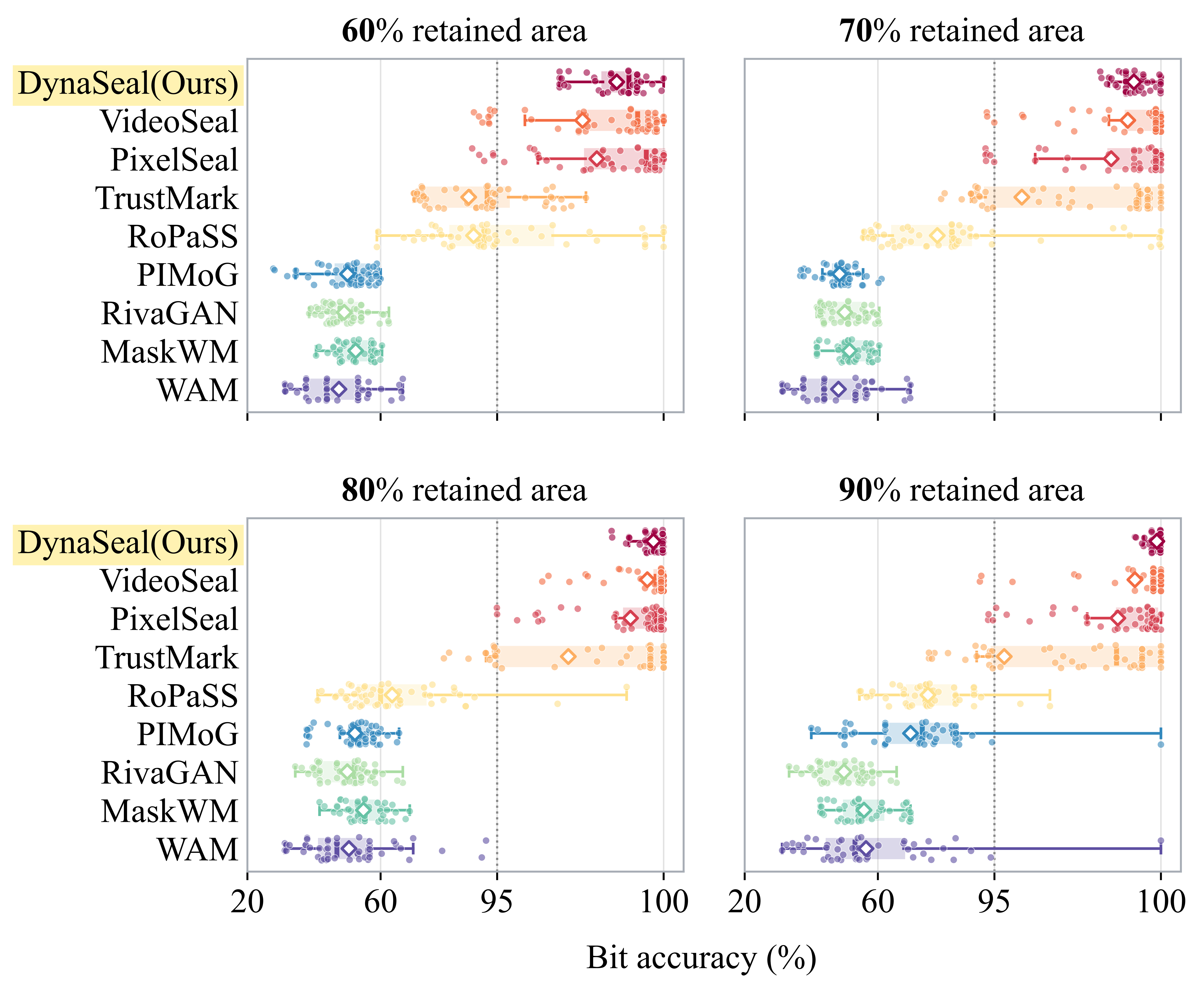}
\caption{\textbf{Robustness to different crops under real fixed-camera screen-shooting.} Points show recording-level accuracy; center lines and open diamonds denote medians and means. The horizontal axis uses a piecewise-linear scale, expanded $10\times$ above 95\%.}
\label{fig:fixed-crops}
\end{figure}

\begin{figure*}[!t]
\centering\includegraphics[width=\linewidth]{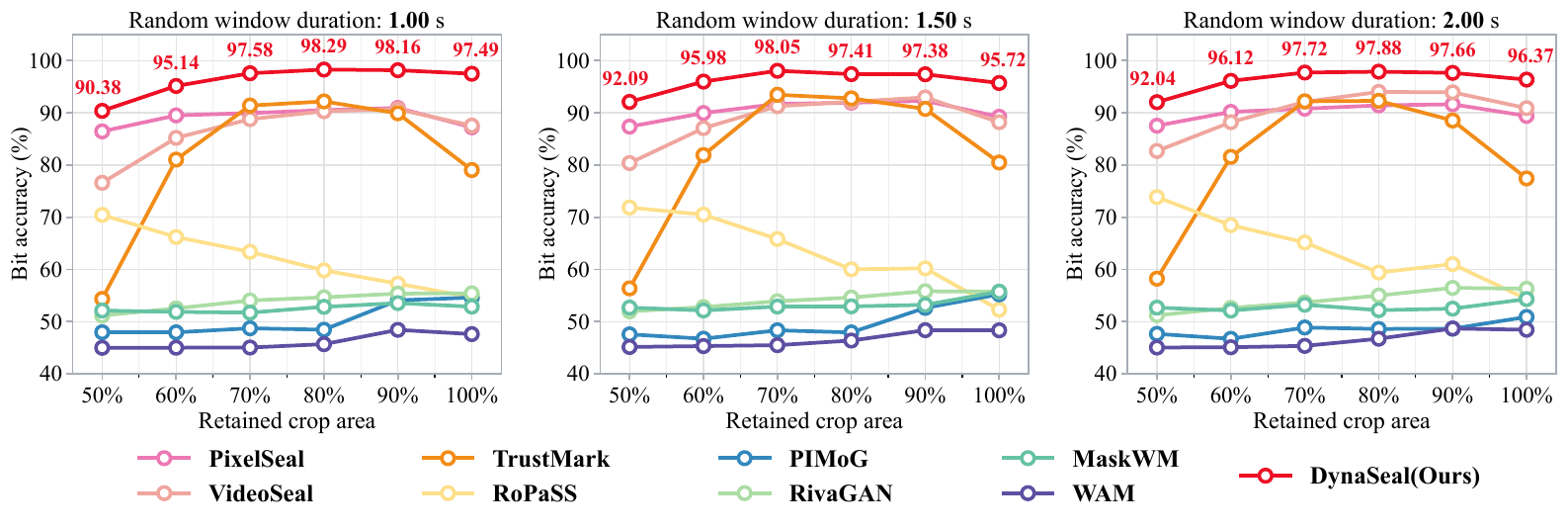}
\caption{\textbf{Watermark recovery under real dynamic screen-shooting.} From left to right, observation durations are 1.00, 1.50, and 2.00\,s. The horizontal axis indicates retained crop area relative to the localized playback region; the vertical axis shows bit accuracy (\%).}
\label{fig:real-coverage}
\end{figure*}

\subsection{Robustness under Real-World Screen-Shooting}
\label{sec:real}
\paragraph{Screen-Shooting Setup.} Videos are displayed on Lenovo Y7000P and M4-powered MacBook Air screens and recorded with a Huawei Pura 70 and an iPhone 17 at 1080p and 30 or 60\,fps. Evaluation includes 50 tripod-mounted recordings at different distances and angles and 200 handheld recordings covering jitter, horizontal and vertical translation, viewpoint changes, and mixed motion. Each handheld movement is repeated at least three times per source video to reduce motion variability. Fixed recordings are cropped to the specified area within the localized playback region, with decoding scores aggregated over the complete valid segment. For handheld recordings, we randomly sample a clip of the specified duration, then select a random crop at the specified retained area within the playback region localized in its first valid frame. Both settings use fixed crop windows resized to the Decoder input resolution and shared cropping and temporal sampling protocols across methods.

\paragraph{Fixed-Camera Screen-Shooting.}

Figure~\ref{fig:fixed-crops} compares watermark recovery across retained areas of 60.00\%--90.00\%. DynaSeal achieves mean bit accuracies of 98.59\%--99.88\%, outperforming all baselines at every area. Even with only 60.00\% of the frame retained, its mean accuracy reaches 98.59\%, with no test recording falling below 96.88\%. PixelSeal\textsuperscript{\cite{pixelseal}} and VideoSeal\textsuperscript{\cite{videoseal}} also achieve high mean accuracy but exhibit greater variability across recordings, whereas DynaSeal's more concentrated results indicate more consistent recovery.

\paragraph{Dynamic Partial Screen-Shooting.}
\begin{table}[htbp]
\centering
\rmfamily
\small\setlength{\tabcolsep}{4pt}
\caption{\textbf{Mean recovery under real dynamic screen-shooting.} Results cover 50.00\%--90.00\% retained areas and 1.00, 1.50, and 2.00\,s windows.}
\label{tab:real-capture-comparison}
\begin{adjustbox}{max width=\linewidth}
\begin{tabularx}{\linewidth}{>{\raggedright\arraybackslash}Xrr}
\toprule
Method & PSNR (dB) $\uparrow$ & Mean ACC (\%) $\uparrow$ \\
\midrule
\textbf{PixelSeal}\textsuperscript{\cite{pixelseal}} & \textbf{45.00} & 90.14 \\
\textbf{VideoSeal}\textsuperscript{\cite{videoseal}} & \textbf{45.00} & 88.42 \\
\textbf{TrustMark}\textsuperscript{\cite{trustmark}} & \textbf{45.00} & 82.46 \\
\textbf{RoPaSS}\textsuperscript{\cite{ropass}} & \textbf{45.00} & 64.90 \\
\textbf{RivaGAN}\textsuperscript{\cite{rivagan}} & \textbf{45.00} & 53.72 \\
\textbf{MaskWM}\textsuperscript{\cite{maskwm}} & \textbf{45.00} & 52.57 \\
\textbf{PIMoG}\textsuperscript{\cite{pimog}} & \textbf{45.00} & 48.72 \\
\textbf{WAM}\textsuperscript{\cite{wam}} & \textbf{45.00} & 46.04 \\
\midrule
\rowcolor[rgb]{1.0,0.95,0.70}
\textbf{DynaSeal(Ours)} & \textbf{45.00} & \textbf{96.13} \\
\bottomrule
\end{tabularx}\end{adjustbox}
\end{table}

Table~\ref{tab:real-capture-comparison} summarizes results at five retained areas of 50.00\%, 60.00\%, 70.00\%, 80.00\%, and 90.00\% and three observation durations of 1.00, 1.50, and 2.00\,s, averaging equally across conditions and recordings. DynaSeal achieves 96.13\% mean bit accuracy, exceeding the strongest baseline, PixelSeal\textsuperscript{\cite{pixelseal}}, by 5.98 percentage points.

Figure~\ref{fig:real-coverage} further presents recovery across retained areas and observation durations. With only 1.00\,s and 50.00\% retained area, DynaSeal achieves 90.38\% accuracy, exceeding the strongest baseline, PixelSeal\textsuperscript{\cite{pixelseal}}, by 3.93 percentage points. PixelSeal\textsuperscript{\cite{pixelseal}}, VideoSeal\textsuperscript{\cite{videoseal}}, and TrustMark\textsuperscript{\cite{trustmark}} show greater degradation at low retained areas. These results demonstrate the transfer of simulation-trained robustness to real screen-shooting under dynamic motion, short durations, and partial visibility.

\begin{figure}[!tbp]
\centering\includegraphics[width=\linewidth]{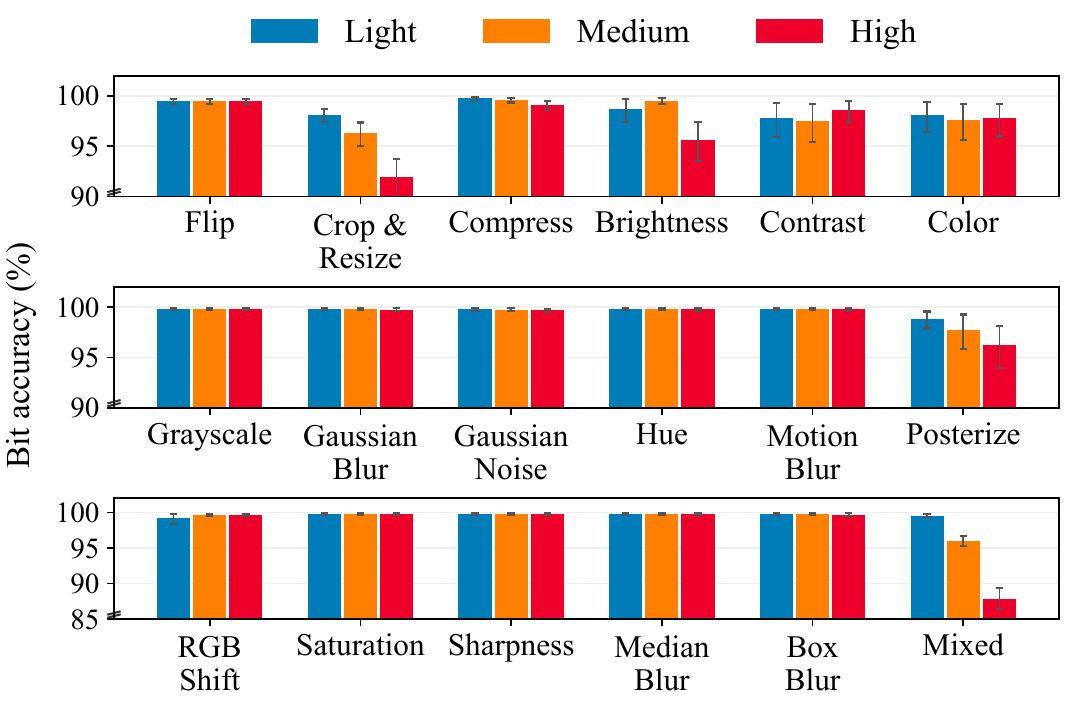}
\caption{\textbf{Robustness of DynaSeal to digital attacks.} Blue/orange/red denote light/medium/high severity. Bars show mean bit accuracy (\%) over 50 videos; error bars are 95\% confidence intervals from 10,000 video-level bootstrap resamples.}
\label{fig:digital}
\end{figure}

\subsection{Ablation Studies}
\label{sec:ablation}
All ablation variants share the same initialization, data, and augmentation settings except for the component under study, and undergo 2,000 joint Encoder--Decoder updates with three paired random seeds. Table~\ref{tab:controlled-ablation} reports the mean and standard deviation of bit accuracy at a matched PSNR of 45.00\,dB.

\paragraph{Appearance Modeling.}
\begin{table}[htbp]
\centering
\renewcommand{\arraystretch}{1.30}
\rmfamily
\small\setlength{\tabcolsep}{1.5pt}
\caption{\textbf{Appearance and dynamic distortion ablations.} Top: appearance modeling; bottom: dynamic modeling. Bit accuracy (\%) is reported as mean $\pm$ standard deviation over three seeds at 45.00\,dB PSNR.}
\label{tab:controlled-ablation}
\begin{adjustbox}{max width=\linewidth}
\begin{tabular*}{\linewidth}{@{\extracolsep{\fill}}lccc}
\toprule
Evaluation & w/o appearance & Physical & \textbf{DynaSeal(Ours)} \\
\midrule
Clean & $\mathbf{98.90 \pm 0.04}$ & $98.72 \pm 0.03$ & $98.71 \pm 0.03$ \\
Appearance & $94.10 \pm 0.17$ & $93.95 \pm 0.17$ & $\mathbf{94.94 \pm 0.19}$ \\
Static & $89.02 \pm 0.10$ & $89.69 \pm 0.09$ & $\mathbf{91.24 \pm 0.11}$ \\
Dynamic & $89.77 \pm 0.03$ & $90.41 \pm 0.05$ & $\mathbf{91.91 \pm 0.06}$ \\
Dynamic + time & $89.18 \pm 0.03$ & $89.88 \pm 0.01$ & $\mathbf{91.49 \pm 0.11}$ \\
\bottomrule
\end{tabular*}\end{adjustbox}
\par\vspace{4pt}
\begin{adjustbox}{max width=\linewidth}
\begin{tabular*}{\linewidth}{@{\extracolsep{\fill}}lcc}
\toprule
Evaluation & w/o HCM & \textbf{DynaSeal(Ours)} \\
\midrule
Clean & $\mathbf{98.72 \pm 0.06}$ & $98.71 \pm 0.03$ \\
Appearance & $\mathbf{95.44 \pm 0.04}$ & $94.94 \pm 0.19$ \\
Static & $81.22 \pm 0.05$ & $\mathbf{91.24 \pm 0.11}$ \\
Dynamic & $82.56 \pm 0.16$ & $\mathbf{91.91 \pm 0.06}$ \\
Dynamic + time & $81.77 \pm 0.11$ & $\mathbf{91.49 \pm 0.11}$ \\
\bottomrule
\end{tabular*}\end{adjustbox}
\end{table}

The upper part of Table~\ref{tab:controlled-ablation} fixes dynamic HCM and compares no appearance module, physical simulation alone, and dual-frequency DNN compensation. Under dynamic geometry and temporal attacks, compensation increases matched-quality accuracy from 89.88\% to 91.49\%, a gain of 1.61 percentage points.

\paragraph{Dynamic Modeling.}
The lower part of Table~\ref{tab:controlled-ablation} fixes the full appearance module. HCM training increases matched-quality accuracy from 81.77\% to 91.49\% under dynamic geometry and temporal attacks. This 9.72-point gain effectively improves recovery under simulated dynamic screen-shooting.

\subsection{Robustness to Digital Attacks}
\label{sec:digital}

Figure~\ref{fig:digital} evaluates robustness beyond screen-shooting. We apply 18 digital attacks directly to watermarked videos at native embedding strength without additional training or fine-tuning, averaging over 50 test videos and 1.00, 1.50, and 2.00\,s windows. DynaSeal maintains high recovery accuracy under most tested attacks: accuracy is 99.11\% under high-severity JPEG compression and 99.68\% under high-severity Gaussian noise. Under stronger attack conditions, it is 91.91\% after crop-and-resize retaining 50.00\% of the frame and 87.86\% after downsampling to 360p followed by H.264 compression at CRF32.

\section{Conclusion}
\label{sec:limits}
We presented DynaSeal, a robust video watermarking framework for dynamic partial screen-shooting. DynaSeal combines physics-based appearance simulation with dual-frequency DNN compensation and integrates HCM with temporal attacks to model motion-induced geometric distortion, changing visible regions, and short observation windows. Experiments demonstrate improved watermark recovery under simulated and real-world screen-shooting, while maintaining high visual quality. In real dynamic screen-shooting, DynaSeal achieves 96.13\% mean bit accuracy and 90.38\% with only 1.00\,s of footage and 50.00\% retained area. Future work will explore recovery under more severe visibility loss and broader shooting conditions.

\clearpage
{\small\bibliographystyle{ieeenat_fullname}\bibliography{main}}

\begin{thebibliography}{34}
\providecommand{\natexlab}[1]{#1}
\providecommand{\url}[1]{\texttt{#1}}
\expandafter\ifx\csname urlstyle\endcsname\relax
  \providecommand{\doi}[1]{doi: #1}\else
  \providecommand{\doi}{doi: \begingroup \urlstyle{rm}\Url}\fi

\bibitem[Ahmadi et~al.(2020)Ahmadi, Norouzi, Karimi, Samavi, and
  Emami]{redmark}
Mahdi Ahmadi, Alireza Norouzi, Nader Karimi, Shadrokh Samavi, and Ali Emami.
\newblock {ReDMark: Framework for residual diffusion watermarking based on deep
  networks}.
\newblock \emph{Expert Systems with Applications}, 146:\penalty0 113157, 2020.

\bibitem[Bui et~al.(2023)Bui, Agarwal, Yu, and Collomosse]{rosteals}
Tu Bui, Shruti Agarwal, Ning Yu, and John Collomosse.
\newblock {RoSteALS}: Robust steganography using autoencoder latent space.
\newblock In \emph{IEEE/CVF Conference on Computer Vision and Pattern
  Recognition Workshops}, 2023.

\bibitem[Bui et~al.(2025)Bui, Agarwal, and Collomosse]{trustmark}
Tu Bui, Shruti Agarwal, and John Collomosse.
\newblock {TrustMark}: Robust watermarking and watermark removal for arbitrary
  resolution images.
\newblock In \emph{IEEE/CVF International Conference on Computer Vision}, pages
  18629--18639, 2025.

\bibitem[Chen et~al.(2025)Chen, Liao, Fang, Guo, Chen, and Wu]{fpsmark}
Mingyue Chen, Xin Liao, Han Fang, Jinlin Guo, Yanxiang Chen, and Xiaoshuai Wu.
\newblock Flexible partial screen-shooting watermarking with provable
  robustness.
\newblock \emph{IEEE Transactions on Circuits and Systems for Video
  Technology}, 35\penalty0 (12):\penalty0 12152--12166, 2025.

\bibitem[Chen et~al.(2026)Chen, Liao, Xia, Wang, Wu, and Wu]{instancewatermark}
Mingyue Chen, Xin Liao, Zhen Xia, Chengyu Wang, Xiaoshuai Wu, and Yufeng Wu.
\newblock {Instance-Level Multi-Watermark Embedding With Mask-Gated Adapter
  Against Partial Screen-Shooting}.
\newblock \emph{IEEE Transactions on Information Forensics and Security},
  21:\penalty0 9335--9350, 2026.

\bibitem[Fang et~al.(2019)Fang, Zhang, Zhou, Cui, and Yu]{ssrw2019}
Han Fang, Weiming Zhang, Hang Zhou, Hao Cui, and Nenghai Yu.
\newblock Screen-shooting resilient watermarking.
\newblock \emph{IEEE Transactions on Information Forensics and Security},
  14\penalty0 (6):\penalty0 1403--1418, 2019.

\bibitem[Fang et~al.(2021)Fang, Chen, Huang, Zhang, Ma, Zhang, and
  Yu]{deeptemplate}
Han Fang, Dongdong Chen, Qidong Huang, Jie Zhang, Zehua Ma, Weiming Zhang, and
  Nenghai Yu.
\newblock Deep template-based watermarking.
\newblock \emph{IEEE Transactions on Circuits and Systems for Video
  Technology}, 31\penalty0 (4):\penalty0 1436--1451, 2021.

\bibitem[Fang et~al.(2022{\natexlab{a}})Fang, Jia, Ma, Chang, and Zhang]{pimog}
Han Fang, Zhaoyang Jia, Zehua Ma, Ee-Chien Chang, and Weiming Zhang.
\newblock {PIMoG}: An effective screen-shooting noise-layer simulation for
  deep-learning-based watermarking network.
\newblock In \emph{Proceedings of the 30th ACM International Conference on
  Multimedia}, 2022{\natexlab{a}}.

\bibitem[Fang et~al.(2022{\natexlab{b}})Fang, Jia, Qiu, Zhang, Zhang, and
  Chang]{deend}
Han Fang, Zhaoyang Jia, Yupeng Qiu, Jiyi Zhang, Weiming Zhang, and Ee-Chien
  Chang.
\newblock {De-END}: Decoder-driven watermarking network.
\newblock \emph{arXiv preprint arXiv:2206.13032}, 2022{\natexlab{b}}.

\bibitem[Fang et~al.(2023)Fang, Chen, Qiu, Liu, Xu, Fang, Zhang, and
  Chang]{denol}
Han Fang, Kejiang Chen, Yupeng Qiu, Jiayang Liu, Ke Xu, Chengfang Fang, Weiming
  Zhang, and Ee-Chien Chang.
\newblock {DeNoL}: A few-shot-sample-based decoupling noise layer for
  cross-channel watermarking robustness.
\newblock In \emph{Proceedings of the 31st ACM International Conference on
  Multimedia}, pages 7345--7353, 2023.

\bibitem[Fernandez et~al.(2024)Fernandez, Elsahar, Yalniz, and
  Mourachko]{videoseal}
Pierre Fernandez, Hady Elsahar, I.~Zeki Yalniz, and Alexandre Mourachko.
\newblock Video seal: Open and efficient video watermarking.
\newblock \emph{arXiv preprint arXiv:2412.09492}, 2024.

\bibitem[Guo et~al.(2024)Guo, Zhu, Li, Yao, and Qin]{dobmark}
Daidou Guo, Xuan Zhu, Fengyong Li, Heng Yao, and Chuan Qin.
\newblock {DoBMark}: A double-branch network for screen-shooting resilient
  image watermarking.
\newblock \emph{Expert Systems with Applications}, 246:\penalty0 123159, 2024.

\bibitem[Hu et~al.(2025)Hu, Zhang, Zhao, Lukas, Li, Guo, Qiu, and
  Zhang]{maskwm}
Runyi Hu, Jie Zhang, Shiqian Zhao, Nils Lukas, Jiwei Li, Qing Guo, Han Qiu, and
  Tianwei Zhang.
\newblock Mask image watermarking.
\newblock \emph{arXiv preprint arXiv:2504.12739}, 2025.

\bibitem[Huang et~al.(2026)Huang, Guo, Ling, Wu, and Fu]{rwpscdld}
Changxi Huang, Jinlong Guo, Hefei Ling, Lei Wu, and GuoBin Fu.
\newblock {RW-PSCDLD: Robust watermarking for partial screen capture via
  decoupled localization and keypoint detection}.
\newblock \emph{Computer Vision and Image Understanding}, 272:\penalty0 104930,
  2026.

\bibitem[Huang et~al.(2023)Huang, Luo, Li, Yang, Xu, and Chang]{arwgan}
Jiangtao Huang, Ting Luo, Li Li, Gaobo Yang, Haiyong Xu, and Chin-Chen Chang.
\newblock {ARWGAN}: Attention-guided robust image watermarking model based on
  {GAN}.
\newblock \emph{IEEE Transactions on Instrumentation and Measurement},
  72:\penalty0 1--17, 2023.

\bibitem[Iwata et~al.(2017)Iwata, Mizushima, and Kise]{mizushima}
Motoi Iwata, Naoyoshi Mizushima, and Koichi Kise.
\newblock {Practical Watermarking Method Estimating Watermarked Region from
  Recaptured Videos on Smartphone}.
\newblock \emph{IEICE Transactions on Information and Systems}, E100.D\penalty0
  (1):\penalty0 24--32, 2017.

\bibitem[Jia et~al.(2022)Jia, Gao, Chen, Hu, Min, Zhai, and Yang]{rihoop}
Jun Jia, Zhongpai Gao, Kang Chen, Menghan Hu, Xiongkuo Min, Guangtao Zhai, and
  Xiaokang Yang.
\newblock {RIHOOP}: Robust invisible hyperlinks in offline and online
  photographs.
\newblock \emph{IEEE Transactions on Cybernetics}, 52\penalty0 (7):\penalty0
  7094--7106, 2022.

\bibitem[Jia et~al.(2021)Jia, Fang, and Zhang]{mbrs}
Zhaoyang Jia, Han Fang, and Weiming Zhang.
\newblock {MBRS}: Enhancing robustness of dnn-based watermarking by mini-batch
  of real and simulated jpeg compression.
\newblock In \emph{ACM International Conference on Multimedia}, 2021.

\bibitem[Jiang et~al.(2025)Jiang, Guo, Li, Hu, Wang, Huang, Hong, and
  Gong]{videomarkbench}
Zhengyuan Jiang, Moyang Guo, Kecen Li, Yuepeng Hu, Yupu Wang, Zhicong Huang,
  Cheng Hong, and Neil~Zhenqiang Gong.
\newblock {VideoMarkBench}: Benchmarking robustness of video watermarking.
\newblock \emph{arXiv preprint arXiv:2505.21620}, 2025.

\bibitem[Li et~al.(2021)Li, Bai, Zhang, Chang, and Shi]{frfsqt}
Li Li, Rui Bai, Shanqing Zhang, Chin-Chen Chang, and Mengtao Shi.
\newblock {Screen-Shooting Resilient Watermarking Scheme via Learned Invariant
  Keypoints and QT}.
\newblock \emph{Sensors}, 21\penalty0 (19):\penalty0 6554, 2021.

\bibitem[Luo et~al.(2020)Luo, Zhan, Chang, Yang, and Milanfar]{distagnostic}
Xiyang Luo, Ruohan Zhan, Huiwen Chang, Feng Yang, and Peyman Milanfar.
\newblock Distortion agnostic deep watermarking.
\newblock In \emph{IEEE/CVF Conference on Computer Vision and Pattern
  Recognition}, 2020.

\bibitem[Luo et~al.(2025)Luo, Li, Chang, Liu, Milanfar, and Yang]{dvmark}
Xiyang Luo, Yinxiao Li, Huiwen Chang, Ce Liu, Peyman Milanfar, and Feng Yang.
\newblock {DVMark: A Deep Multiscale Framework for Video Watermarking}.
\newblock \emph{IEEE Transactions on Image Processing}, 34:\penalty0
  4371--4385, 2025.

\bibitem[Ma et~al.(2022)Ma, Guo, Hou, Yang, Li, Jia, and Xie]{cin}
Rui Ma, Mengxi Guo, Yi Hou, Fan Yang, Yuan Li, Huizhu Jia, and Xiaodong Xie.
\newblock {Towards Blind Watermarking: Combining Invertible and Non-invertible
  Mechanisms}.
\newblock In \emph{Proceedings of the 30th ACM International Conference on
  Multimedia}, pages 1532--1542, 2022.

\bibitem[Ma et~al.(2025)Ma, Fang, Yang, Chen, and Zhang]{ropass}
Zehua Ma, Han Fang, Xi Yang, Kejiang Chen, and Weiming Zhang.
\newblock {RoPaSS}: Robust watermarking for partial screen-shooting scenarios.
\newblock In \emph{Proceedings of the AAAI Conference on Artificial
  Intelligence}, 2025.

\bibitem[Sander et~al.(2025)Sander, Fernandez, Durmus, Furon, and Douze]{wam}
Tom Sander, Pierre Fernandez, Alain Durmus, Teddy Furon, and Matthijs Douze.
\newblock Watermark anything with localized messages.
\newblock In \emph{International Conference on Learning Representations}, 2025.

\bibitem[Sou{\v c}ek et~al.(2025)Sou{\v c}ek, Fernandez, Elsahar, Rebuffi,
  Lacatusu, Tran, Sander, and Mourachko]{pixelseal}
Tom{\'a}{\v s} Sou{\v c}ek, Pierre Fernandez, Hady Elsahar, Sylvestre-Alvise
  Rebuffi, Valeriu Lacatusu, Tuan Tran, Tom Sander, and Alexandre Mourachko.
\newblock Pixel seal: Adversarial-only training for invisible image and video
  watermarking.
\newblock \emph{arXiv preprint arXiv:2512.16874}, 2025.

\bibitem[Tancik et~al.(2020)Tancik, Mildenhall, and Ng]{stegastamp}
Matthew Tancik, Ben Mildenhall, and Ren Ng.
\newblock {StegaStamp}: Invisible hyperlinks in physical photographs.
\newblock In \emph{IEEE/CVF Conference on Computer Vision and Pattern
  Recognition}, 2020.

\bibitem[Tsuboyama et~al.(2025)Tsuboyama, Takahashi, Iwata, and
  Kise]{reshot3dunet}
Takaharu Tsuboyama, Ryota Takahashi, Motoi Iwata, and Koichi Kise.
\newblock Video watermarking method based on {3D U-Net} robust against
  re-shooting.
\newblock \emph{IEICE Transactions on Information and Systems}, E108-D\penalty0
  (4):\penalty0 311--319, 2025.

\bibitem[Wang et~al.(2026)Wang, Liao, and Wu]{recmark}
Zhengdong Wang, Xin Liao, and Yufeng Wu.
\newblock {Robust Deep Video Watermarking Against Camera Recording Attacks via
  Temporal Distortion Modeling and Synchronization}.
\newblock \emph{IEEE Transactions on Circuits and Systems for Video
  Technology}, 2026.

\bibitem[Wengrowski and Dana(2019)]{lfm}
Eric Wengrowski and Kristin Dana.
\newblock Light field messaging with deep photographic steganography.
\newblock In \emph{IEEE/CVF Conference on Computer Vision and Pattern
  Recognition}, pages 1515--1524, 2019.

\bibitem[Woo et~al.(2023)Woo, Debnath, Hu, Chen, Liu, Kweon, and
  Xie]{convnextv2}
Sanghyun Woo, Shoubhik Debnath, Ronghang Hu, Xinlei Chen, Zhuang Liu, In~So
  Kweon, and Saining Xie.
\newblock {ConvNeXt V2}: Co-designing and scaling {ConvNets} with masked
  autoencoders.
\newblock In \emph{IEEE/CVF Conference on Computer Vision and Pattern
  Recognition}, 2023.

\bibitem[Wu et~al.(2026)Wu, Liao, Wang, Fang, Wu, Chen, and Wang]{s2r}
Yufeng Wu, Xin Liao, Baowei Wang, Han Fang, Xiaoshuai Wu, Mingyue Chen, and
  Guiling Wang.
\newblock {Sim-to-Real: An Unsupervised Noise Layer for Screen-Camera
  Watermarking Robustness}.
\newblock In \emph{Proceedings of the AAAI Conference on Artificial
  Intelligence}, pages 1303--1310, 2026.

\bibitem[Zhang et~al.(2019)Zhang, Xu, Cuesta-Infante, and
  Veeramachaneni]{rivagan}
Kevin~Alex Zhang, Lei Xu, Alfredo Cuesta-Infante, and Kalyan Veeramachaneni.
\newblock Robust invisible video watermarking with attention.
\newblock \emph{arXiv preprint arXiv:1909.01285}, 2019.

\bibitem[Zhu et~al.(2018)Zhu, Kaplan, Johnson, and Fei-Fei]{hidden}
Jiren Zhu, Russell Kaplan, Justin Johnson, and Li Fei-Fei.
\newblock {HiDDeN}: Hiding data with deep networks.
\newblock In \emph{European Conference on Computer Vision}, 2018.

\end{thebibliography}
\clearpage
\onecolumn
\newgeometry{margin=0pt,noheadfoot,twocolumn=false}
\makeatletter\@twocolumnfalse\makeatother
\setlength{\columnwidth}{\textwidth}\setlength{\linewidth}{\textwidth}\setlength{\hsize}{\textwidth}
\microtypesetup{activate=false}
\pagestyle{empty}
% Fixed-layout transcription of the final v2 supplement, including post-production changes.
\setlength{\unitlength}{1bp}
\setlength{\parindent}{0pt}
\newcommand{\place}[3]{\put(0,0){\kern#1bp\raisebox{-#2bp}[0pt][0pt]{#3}}}
% x, baseline, target width, font size, text
\ExplSyntaxOn\cs_new:Npn \ratioWidth #1#2 {\fp_eval:n { \dim_to_fp:n {#1bp} / \dim_to_fp:n {#2} }}\ExplSyntaxOff
\newcommand{\Line}[5]{\place{#1}{#2}{\fontsize{#4bp}{#4bp}\selectfont\sbox{\formula}{#5}\ifdim\wd\formula>0pt\scalebox{\ratioWidth{#3}{\wd\formula}}[1]{\usebox{\formula}}\fi}}
\newcommand{\Rule}[5]{\place{#1}{#2}{\color[HTML]{#5}\rule{#3bp}{#4bp}}}
\newsavebox{\formula}
\newcommand{\Formula}[4]{\place{#1}{#2}{\sbox{\formula}{$\displaystyle #4$}\makebox[236.25bp][c]{\ifdim\wd\formula>198bp\resizebox{198bp}{!}{\usebox{\formula}}\else\usebox{\formula}\fi}\llap{(#3)}}}

\noindent
\clearpage
\end{document}